\documentclass{article}

\PassOptionsToPackage{numbers,sort&compress}{natbib}
\usepackage[final,dblblindworkshop]{neurips_2026}
\workshoptitle{Muslims in ML (MusIML)}

\usepackage[utf8]{inputenc}
\usepackage[T1]{fontenc}
\usepackage{hyperref}
\usepackage{url}
\usepackage{booktabs}
\usepackage{amsfonts}
\usepackage{nicefrac}
\usepackage{microtype}
\usepackage{graphicx}
\usepackage{amsmath}
\usepackage{caption}

\title{When High Accuracy Misleads: Unequal False-Positive Risk
and Bias in AI-Text Detection}

\author{%
Muhammad Yousaf Rehman$^{1,\dagger}$\quad
Muhammad Islam$^{2,3,*,\dagger}$\\[6pt]
\normalfont\small $^{1}$SPECS, University of Hertfordshire, Hatfield, UK\\[3pt]
\normalfont\small $^{2}$College of Science and Engineering, James Cook University,\\
\normalfont\small Cairns, QLD 4878, Australia\\[3pt]
\normalfont\small $^{3}$Centre for AI and Data Science Innovation, James Cook University,\\
\normalfont\small Cairns, QLD 4878, Australia\\[5pt]
\normalfont\small $^{*}$Corresponding author. Email: \texttt{muhammad.islam1@jcu.edu.au}\\[3pt]
\normalfont\small $^{\dagger}$These authors contributed equally to this work.
}

\date{}
\hypersetup{pdftitle={When High Accuracy Misleads: Unequal False-Positive Risk and Bias in AI-Text Detection},
 pdfauthor={Muhammad Yousaf Rehman and Muhammad Islam}}

\begin{document}
\maketitle

\begin{abstract}
AI-text detectors are increasingly studied for educational assessment. Of their
two errors, one falls on the student: a false positive, where authentic work is
marked as AI-generated. Detectors are judged by overall accuracy, which counts
the mistakes but not who they fall on. We examine this with PROBE
(Protocol for Robustness and Bias Evaluation), holding out one of 15 topics
at a time from 44{,}861 student assignments and scoring only the topic
withheld. Every verdict is joined to the grade an
independent rater gave the same work. False-positive rates on authentic writing
then rise at every step, from 0.92\% at grade 1 to 5.18\% at grade 6, a
5.6-fold difference. The most highly graded writing carries the greatest risk
of being wrongly flagged. Within grade
bands, flagged work carries denser formal discourse markers than passed work,
consistent with the detector responding to formal register rather than grade
itself, though our design does not establish it. These detectors
look strong by conventional measures, averaging 98.11\% and 98.18\% on the
unseen topic. Yet an authorship-blind control counting only word frequencies
averages 98.88\%, so accuracy alone does not establish authorship detection.
High aggregate accuracy can therefore coexist with unequal false-positive risk,
and evaluation for educational use should report how errors are distributed
across students, not accuracy alone. Corpus, code and per-fold
results: \url{https://anonymous.4open.science/r/GRADE-Study-B584}.
\end{abstract}

\vspace{0.5em}

\section{Introduction}

Generative language models can produce student assignments that are hard to
distinguish from work a student wrote, and AI-text detectors have been proposed
as a response. Where one is used in educational assessment, a false positive
means authentic work is treated as AI-generated, placing that student under
suspicion for work they did themselves \cite{giray2024}.

Detectors are usually evaluated by aggregate accuracy, and reported figures are
high: recent work reports Macro F1 of 99.78\% and 98.10\%, rising to 100.00\%
on one corpus \cite{qorich2025}. An aggregate counts the mistakes, not who
they fall on. Two detectors with the same accuracy can distribute their
false positives very differently, and only one distribution may be acceptable
where the error falls on a named person. Accuracy and the distribution of error
are therefore separate requirements, a distinction established in automated
essay scoring, where the systems that score most accurately are not always
those that score most equitably \cite{yang2024,schaller2024,huang2026}.

Detector errors are known to be uneven. Liang et al. show that detectors flag
non-native English writing as generated far more often than native writing,
tracing this to lower lexical variety read as a machine signature
\cite{liang2023}. Their result establishes the form of the concern: a detector
can respond to properties of writing that travel with who the writer is. Which
properties, and so which students, depends on the setting.

One grouping has not been examined directly: the assessed quality of the
authentic writing itself. Fairness work in automated scoring conditions on
proficiency because a score gap between stronger and weaker writers may reflect
a real difference in what is predicted \cite{chen2026}. Detection lacks that
ambiguity. Every authentic assignment carries the same ground-truth label,
however well written, so a gap in false-positive rate across student groups is
a gap in error rates and nothing else.

We study this with PROBE, which joins detector verdicts to grades assigned by
independent human raters for the same assignments. \textbf{RQ1.} When authentic
student work is incorrectly flagged, are those errors distributed evenly across
levels of assessed writing quality? \textbf{RQ2.} How much of a detector's
accuracy transfers to a topic absent from training, and can a control that
cannot represent authorship reproduce it? RQ2 gives RQ1 its context: a
disparity matters more, not less, when the detector producing it looks accurate
by the usual measures.

One topic is held out at a time from 44{,}861 student assignments covering 15
topics; each detector is fine-tuned on the remaining 14 and scored only on the
topic withheld, with two authorship-blind controls refitted per fold. False
positives on authentic work rise at every step from 0.92\% at grade 1 to 5.18\%
at grade 6. The detectors nonetheless transfer, averaging 98.11\% and 98.18\%,
while the word-frequency control averages 98.88\%. We make three contributions:

\begin{itemize}\itemsep2pt

    \item We provide empirical evidence that false positives on authentic student writing increase from 0.92\% at grade 1 to 5.18\% at grade 6--a 5.6-fold difference, revealing unequal false-positive risk across assessed writing quality.

    \item We identify the density of formal discourse markers as a candidate correlate of this disparity through a within-grade-band analysis, while treating the finding as an association rather than an established causal mechanism.

    \item We demonstrate that aggregate accuracy does not establish authorship detection, as an authorship-blind word-frequency control achieves comparable or higher accuracy than both detectors on held-out topics.
\end{itemize}
\section{Related Work}
\label{sec:related}

We take three lines of work in turn, asking what each establishes and what it
leaves open.

\subsection{Error distribution in educational AI}

Work situated in education is difficult to reconcile with accuracies from 98\%
to 100\%. Weber-Wulff et al. evaluate fourteen tools and find none reliable
enough for academic-integrity decisions, degrading further under obfuscation
\cite{weberwulff2023}; Sadasivan et al. give theoretical grounds suggesting
reliable detection may not be achievable as generated and human text converge
\cite{sadasivan2023}; and the false positives that remain fall on authentic
writers who must answer for work they did \cite{giray2024}.

Liang et al. bear most directly on RQ1: they show detectors flag non-native
English writing as generated far more often than native writing
\cite{liang2023}, though their non-native and native writing come from
different sources, so writer group and corpus vary together. Automated essay
scoring has developed the complementary apparatus: accuracy and fairness
evaluated jointly rather than in sequence \cite{yang2024,huang2026},
disparities compared across algorithms and training compositions rather than
attributed to ``the model'' \cite{schaller2024}, and comparisons conditioned on
proficiency so a gap between stronger and weaker writers is not mistaken for
predictive bias \cite{chen2026}. Detection inverts that last difficulty, since
authentic work carries one label regardless of quality. What has been missing
is a corpus carrying both the verdict and independently recorded writer
characteristics for the same assignments, which Section~3 constructs.

\subsection{In-distribution evaluation}

Detection is usually posed as supervised binary classification: an encoder is
fine-tuned on a corpus pairing human-written documents with generated ones, and
scored on held-out items from that same corpus. Qorich and
El Ouazzani are representative of the strongest current results, fine-tuning
GPT-2, RoBERTa and BART on two corpora and benchmarking their best model on
three more \cite{qorich2025}, each scored within the corpus it was fitted on.
The pattern holds in work that takes interpretability seriously: a DeBERTa-v3
detector reporting 98.21\% validation accuracy adds token-level explanations
\cite{sentinel2026}, and a retrieval-augmented detector adds an explanation
layer and defences against paraphrasing \cite{rag2026}.

This design establishes a ceiling, not an explanation. Scoring within a corpus
trains on most of the items it evaluates, so a detector that had memorised those
topics' vocabulary, and learned nothing transferable, would still score well;
without an authorship-blind comparison on the same items, a high accuracy is
consistent with either. It constrains the fairness question too: the group difference
under 2\% reported in \cite{qorich2025} is computed on corpora carrying no
demographic field, so no student grouping stands behind it. Neither limitation is peculiar to these studies;
both follow from a protocol the field has settled on.

\subsection{Distribution shift}

Robustness under shift is an established concern, and the benchmarks built to
measure it are explicit about which shift they vary. RAID spans eleven
generators, eight domains and eleven adversarial attacks, and finds detectors
degrade sharply outside their tuning conditions \cite{raid2024}. MAGE reports
substantial degradation on generators unseen in training \cite{mage2024}, and
paraphrasing is a documented evasion strategy \cite{krishna2023}. These vary
the generator, the genre, the provenance and the presence of an adversary ---
none of which is the shift a running course produces. Within a programme the
cohort, marking scheme and available generators stay largely fixed from term to
term, while the topic is replaced. Varying one factor and holding the rest is
what makes the resulting number a property of topic shift, and it is the
design PROBE constructs. Paraphrase evasion is a different threat, and we do
not evaluate it here.

\section{Dataset Collection}

Answering both questions requires a corpus of student assignments large enough
for 15 held-out folds, labelled with the topic each assignment answers, and
joinable to real writer information. The topic label is the binding
constraint: leave-one-topic-out cannot be run without it, and most public
detection corpora do not record it.

We therefore use DAIGT \cite{daigt2024}, a community-assembled corpus that
does. It pairs student assignments drawn from PERSUADE \cite{crossley2024},
argumentative writing by United States students in grades 6 to 12 across 15
topics, with generated assignments from 16 named models including Llama-2,
Mistral, Claude, PaLM and Falcon. The same PERSUADE assignment can appear in
more than one source row, so we deduplicate on normalised text; otherwise a
later split could place one copy in training and another in test. After
deduplication, and after discarding a handful of rows that were too short or
carried inconsistent labels, this leaves \textbf{44,861 assignments across 15
topics}, 27,367 student to 17,494 generated.
Table~\ref{tab:examples} gives a representative example of each class.

\begin{table}[!ht]
\centering
\small
\caption{Two example excerpts from the corpus, both answering the
``Driverless cars'' topic: one written by a student, one generated by
Cohere Command.}
\label{tab:examples}
\begin{tabular}{@{}lp{0.78\linewidth}@{}}
\toprule
\textbf{Class} & \textbf{Excerpt} \\
\midrule
Student &
``i am all against driverless cars because there are many problems with
this and there always will be, but for example cars will be more like
trains...'' \\
\addlinespace
AI-generated &
``Many people believe that the invention of driverless cars is a major
step forward for technology, and that someday, all cars will be
driverless...'' \\
\bottomrule
\end{tabular}
\end{table}

PERSUADE additionally records, for each assignment, the holistic grade awarded
by human raters on a 1 to 6 scale, the school year, whether English is an
additional language, and indicators of economic disadvantage and disability
\cite{crossley2024}. Matched on exact text, it covers 25,995 of the 27,367
student assignments, or 95\%. PERSUADE contains no generated text and is
therefore never trained on: it is a reference layer applied to the detectors'
verdicts, and it is what makes RQ1 answerable.

\section{Methodology}

\begin{figure}[t]
\centering
\includegraphics[width=\textwidth]{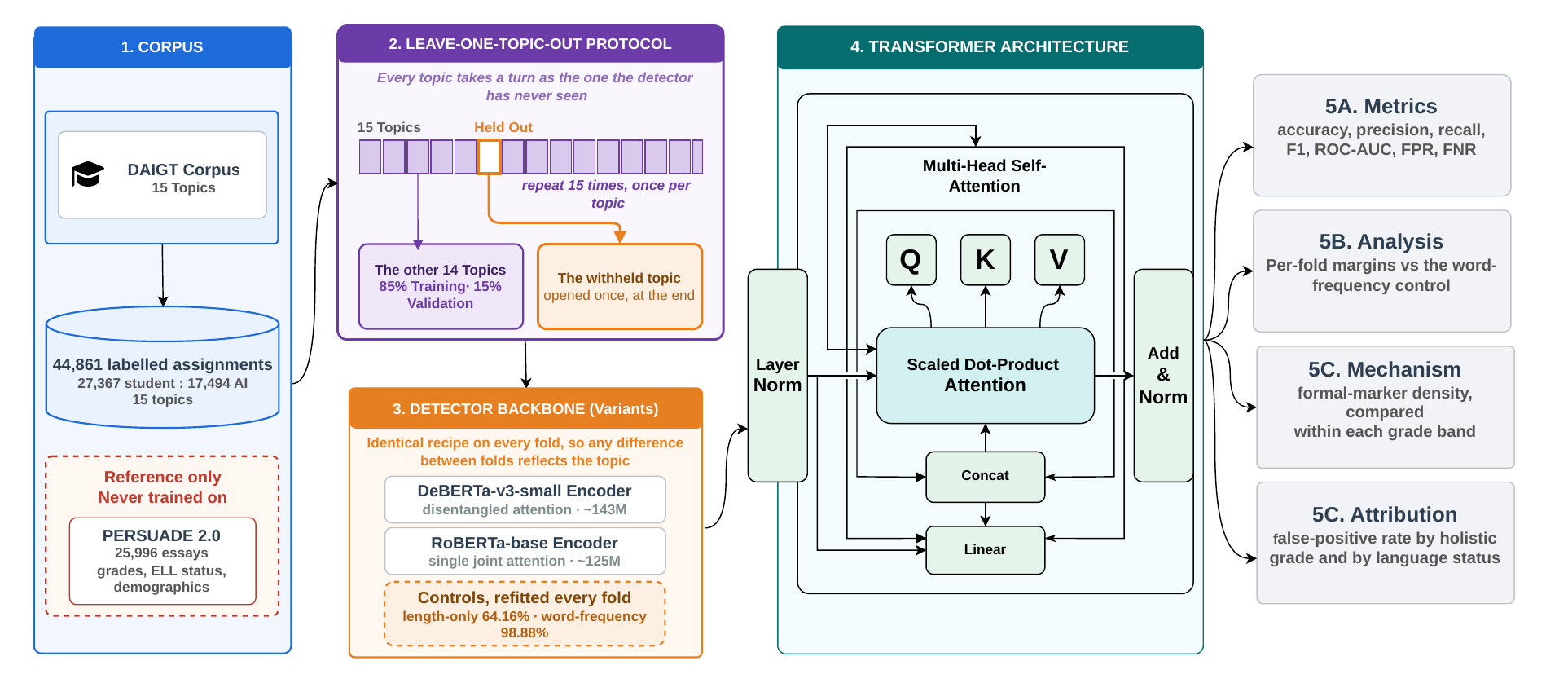}
\caption{The PROBE protocol. The corpus is deduplicated to 44{,}861
assignments across 15 topics. One topic is held out at a time: both encoders are fine-tuned under one
recipe on the remaining 14 and marked on the one withheld. Three split
properties are enforced by audits that halt the study rather than warn, and
two controls that cannot recognise authorship are refitted on every fold.
Teacher-assigned grades and writer characteristics are then joined to the
verdicts, so each false positive on authentic work is attributed to the
student who wrote the assignment.}
\label{fig:arch}
\end{figure}

The protocol has three parts: a detector fine-tuned the same way on every fold,
a leave-one-topic-out split, and an attribution step joining verdicts back to
the writer of each assignment (Figure~\ref{fig:arch}).

\paragraph{Detectors.}
We experiment with two architecturally distinct pretrained language encoders,
continuing training on each with full, end-to-end fine-tuning for binary
classification. \texttt{deberta-v3-small} uses disentangled attention,
decomposing the score between positions $i$ and $j$ into content-to-content,
content-to-position and position-to-content terms. \texttt{roberta-base}
computes a single undecomposed attention over content and position jointly. The
two are not matched in scale: \texttt{deberta-v3-small} has more parameters in
total ($\approx$143M against $\approx$125M), but most sit in a vocabulary
embedding roughly 2.5 times larger, leaving a 6-layer transformer body of
$\approx$45M against RoBERTa's 12 layers and $\approx$86M. Running the rotation
once per encoder, with the recipe and split protocol fixed, is therefore a
replication across architectures rather than a capacity-controlled comparison.
Training is identical across both encoders and all 15 folds
(Table~\ref{tab:recipe}), giving 30 runs, and nothing is tuned per topic, so a
difference between folds reflects the topic rather than the effort spent on
it.

\paragraph{The leave-one-topic-out protocol.}
The protocol is grouped cross-validation with the topic as the group, in the
manner of leave-one-subject-out designs in clinical machine learning. Each of
the 15 topics is held out in turn; the other 14 are divided 85\% to fit the
detector and 15\% to decide when to stop, and the withheld topic is opened
once at the end. Grouping on the topic prevents the leakage an item-level
split permits, since assignments answering one topic share topic vocabulary.
Cohort, marking scheme and generators are held fixed, so a difference between
folds is attributable to the topic.

\paragraph{What the split guarantees.}
The same assignment text can arrive from more than one source row, so we
enforce three properties on every fold rather than assuming them. No assignment
from the held-out topic appears in training or in the stopping portion; no
text appears in more than one portion; and every portion carries equal numbers
of student-written and generated assignments, fixing a guessing detector at
50\%. Each is checked by an audit that halts the study rather than warning, so
a violation cannot pass unnoticed into a reported number. All 15 folds pass.

\paragraph{Controls.}
Accuracy alone cannot say whether a detector has learned anything about
authorship, because a method that plainly has not may reach the same number.
Alongside every detector we therefore fit two \emph{authorship-blind controls},
refitted on that fold's training portion and scored on its held-out topic. The
first sees one number per assignment, its length; the second sees which words
appear and how often, with no representation of order, syntax or meaning.
Neither has any notion of who wrote a text, so exceeding them is necessary
before an accuracy can be credited to something they cannot see. Length is a
low bar by construction, the median student assignment running 2,131 characters
against 1,974 generated; word frequency is the informative comparison, refitted
per fold because the class balance does not hold on every topic.

\paragraph{Attributing the errors.}
For RQ1 we take every authentic assignment in a held-out topic, join the
detector's verdict to what PERSUADE records about its writer on the assignment
identifier, and report the false-positive rate per group. Only authentic work
enters this analysis, since a false positive is defined only on work a student
wrote.

\section{Results and ablation}

Generated text is the positive class, so a false positive is an authentic
student assignment flagged as generated. Training is stochastic, so we rest the
argument on aggregates over the 30 runs rather than on the ordering of adjacent
folds.

\begin{table}[t]
\centering
\small
\caption{Training configuration, fixed before the first fold and identical
across both encoders, all 15 folds and the in-fold controls.}
\label{tab:recipe}
\begin{tabular}{@{}ll@{}}
\toprule
\textbf{Setting} & \textbf{Value} \\
\midrule
Conditions        & \texttt{deberta-v3-small}, \texttt{roberta-base} \\
Initialisation    & pretrained checkpoint, fresh head \\
Max token length  & 256 \\
Optimiser         & AdamW \\
Learning rate     & $2\times10^{-5}$ \\
Batch size        & 8 \\
Epochs            & 5 \\
Loss              & cross-entropy \\
Fine-tuning       & full, encoder and classifier \\
Checkpoint        & best on the stopping portion \\
Random seed       & 42 \\
Total runs        & 15 folds $\times$ 2 encoders $=$ 30 \\
\bottomrule
\end{tabular}
\end{table}
\subsection{RQ1: How the false positives are distributed}

Pooled over the 15 held-out folds, the false-positive rate on authentic work
rises with grade at every step, from 0.92\% at grade 1 to 5.18\% at grade 6, a
5.6-fold increase with no reversal across the six bands
(Table~\ref{tab:fairness}). The rates are small in absolute terms, which is
what makes the pattern worth reporting: a detector can be accurate in aggregate
while still flagging the most highly graded writing most often. On the 637
grade-6 assignments, that is 33 authentic assignments flagged as generated.

Because every authentic assignment carries the same ground-truth label, this
gradient cannot reflect a genuine difference in the quantity being predicted.
It is a difference in error rates, and where the error attaches to a named
student it means the risk of being wrongly flagged is not shared equally.

English-language status runs opposite to prior work: writers for whom English
is an additional language are flagged at 0.63\% against 2.87\% for other
writers. Liang et al. find non-native writers over-flagged \cite{liang2023};
here they are under-flagged. The designs measure different things, since their
comparison spans corpora while ours holds cohort, topic and rater fixed. A
reading consistent with both is that the disparity tracks a property of the
writing rather than the writer category, which Section~\ref{sec:formality}
tests. The other characteristics PERSUADE records point the same way: writers
not identified as economically disadvantaged are flagged at 4.41\% against
1.52\%, and those not identified as having a disability at 3.43\% against
1.58\%. Across all four groupings the flag falls more often on the more
advantaged group.

\begin{table}[tb]
\centering
\caption{The false-positive rate on authentic student work, pooled
over the 15 held-out folds. Every figure counts authentic assignments the
detector flagged as generated.}
\label{tab:fairness}
\small
\begin{tabular}{@{}lrr@{}}
\toprule
\textbf{Writer group} & \textbf{Assign.} & \textbf{FP rate} \\
\midrule
\multicolumn{3}{@{}l}{\emph{by holistic grade}} \\
\quad 1 (weakest)   & 434   & 0.92 \\
\quad 2             & 2{,}314 & 1.30 \\
\quad 3             & 3{,}805 & 1.47 \\
\quad 4             & 3{,}846 & 3.35 \\
\quad 5             & 2{,}166 & 4.29 \\
\quad 6 (strongest) & 637   & 5.18 \\
\midrule
\multicolumn{3}{@{}l}{\emph{by English-language status}} \\
\quad EAL           & 1{,}271  & 0.63 \\
\quad Not EAL       & 11{,}483 & 2.87 \\
\bottomrule
\end{tabular}
\end{table}

\subsection{Formality as a candidate explanation}
\label{sec:formality}

The detector never sees a grade, so grade cannot be the feature it responds to;
it sees text. Which property of more highly graded writing might attract a
flag? Formal register is one candidate: generated assignments here carry formal
discourse markers at roughly four times the rate of student assignments, 7.78
per thousand words against 1.92. A detector could learn formal polish as
evidence of generation, and would then flag the students who write most
formally --- disproportionately those marked highest. Separating the two means
asking whether marker density distinguishes flagged from passed assignments
\emph{within} a grade band, where grade is held constant, as fairness work on
scoring conditions on proficiency \cite{chen2026}. We use every authentic
assignment, and fixed the marker list from the discourse literature beforehand.

\begin{figure}[tb]
\centering
\includegraphics[width=0.78\textwidth]{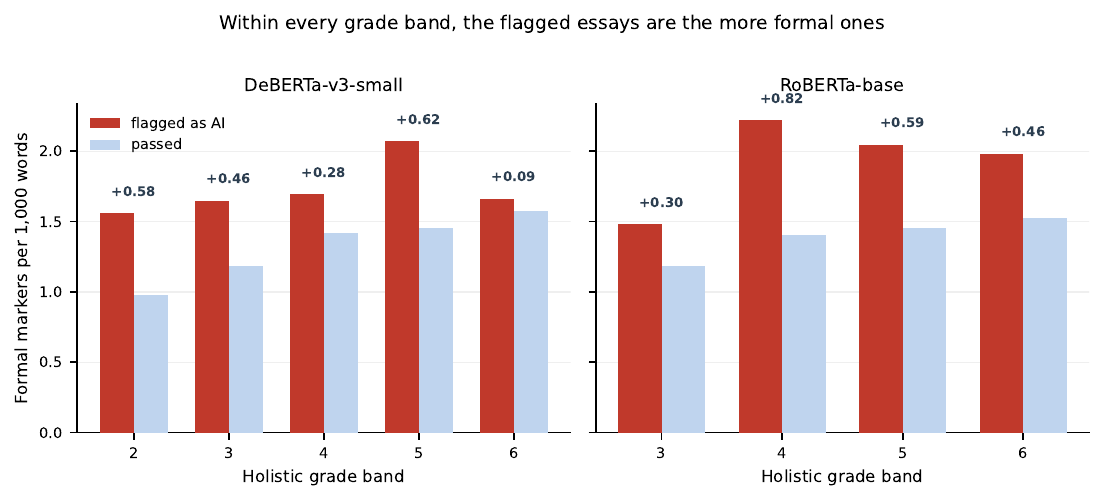}
\caption{Formal discourse-marker density in authentic assignments the detector
flagged against those it passed, compared within each grade band. The flagged
assignments are denser in every band, so grade alone does not account for which
work is flagged.}
\label{fig:markers}
\end{figure}

The comparison runs the same way in all five bands with enough flagged
assignments to support it. Flagged work carries denser formal markers than
passed work from the same band, by 1.30 markers per thousand words at grade 2,
1.41 at grade 3, 1.08 at grade 4 and 1.77 at grade 5
(Figure~\ref{fig:markers}). At grade 6 the difference is 0.66 on 33 flagged
assignments, so that band constrains the pattern least. These are unweighted
means rather than a significance-tested effect, reported as consistent
directional evidence that grade alone does not account for which work is
flagged. A token-attribution check with LIME \cite{ribeiro2016} over 60 flagged
assignments surfaced mostly ordinary content words and was uninformative at
that sample size.

We read this as the detector responding partly to formal register rather than
to authorship, a reading the evidence is consistent with without establishing,
since neither check manipulates formality and observes the verdict change. It
also accounts for the English-language result, since writers for whom English
is an additional language use these markers less densely on average.

\subsection{RQ2: What survives an unseen topic}

A disparity of this size would matter less if the detector were plainly weak.
It is not. Accuracy on the held-out topic ranges from 93.47\% to 99.61\% for
\texttt{deberta-v3-small}, averaging 98.11\%, and from 90.06\% to 99.84\% for
\texttt{roberta-base}, averaging 98.18\%, clearing the length-only control on
every fold by 34.0 points on average. By the measure ordinarily reported, both
look strong.

\begin{figure}[tb]
\centering
\includegraphics[width=\textwidth]{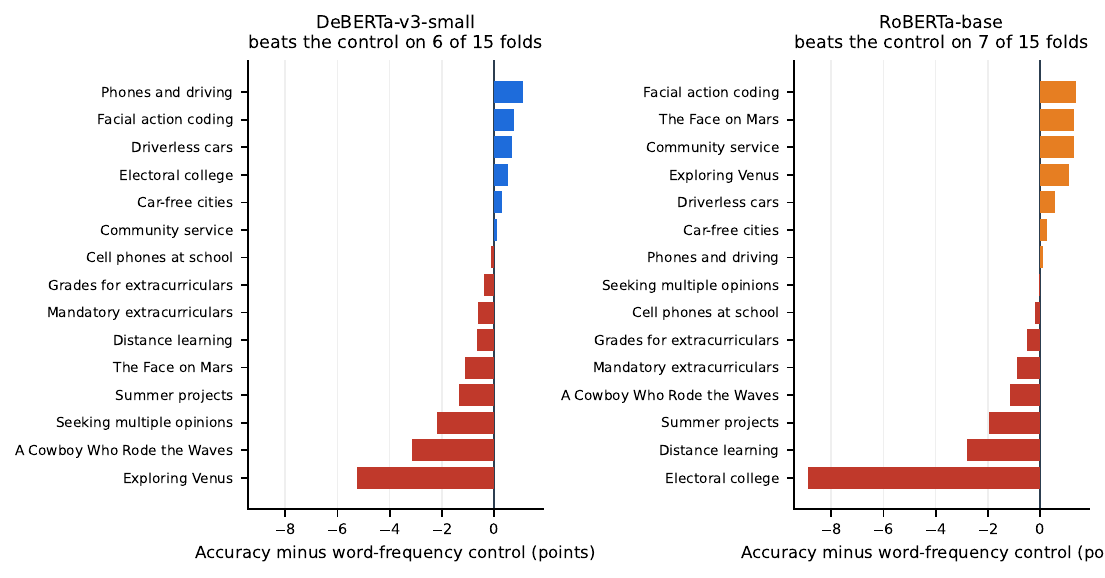}
\caption{Accuracy minus the word-frequency control on each held-out
topic, both encoders. Bars to the left of zero are topics where a
method that cannot recognise authorship scored at least as well as the
fine-tuned detector.}
\label{fig:margins}
\end{figure}

The word-frequency control changes what that number means. Refitted on each
fold's training portion and scored on the same held-out topic, it averages
98.88\%, above both encoders, and is the better of the two on 9 of 15 folds
against DeBERTa and 8 of 15 against RoBERTa (Table~\ref{tab:loto},
Figure~\ref{fig:margins}). A classifier seeing only which words appear and how
often is therefore competitive with a fine-tuned transformer. If this accuracy
is attainable by a method that cannot represent authorship, reporting it does
not establish that a detector is detecting authorship, whether or not the test
topic was unseen --- so it applies equally to the in-distribution figures in
Section~\ref{sec:related}. We do not claim these detectors represent nothing
beyond vocabulary; establishing what they do represent would need evidence this
design does not provide.

\begin{table}[tb]
\centering
\small
\caption{Leave-one-topic-out, all 15 folds, seed 42, identical
recipe for both encoders. Each row trains on the other 14 topics and
marks only the one named; generated text is the positive class and all
figures are percentages. $\Delta$ is accuracy minus the word-frequency
control fitted on that same fold. Both encoders rank almost perfectly on
every topic, and both lose accuracy where the decision threshold does
not transfer.}
\label{tab:loto}
\begin{tabular}{@{}lrrrrrrr@{}}
\toprule
& & \multicolumn{2}{c}{\textbf{DeBERTa-v3}} & \multicolumn{2}{c}{\textbf{RoBERTa}}
& \multicolumn{2}{c}{\textbf{$\Delta$ vs control}} \\
\cmidrule(lr){3-4}\cmidrule(lr){5-6}\cmidrule(lr){7-8}
\textbf{Held-out topic} & \textbf{Test $n$} & \textbf{Acc} & \textbf{AUC} & \textbf{Acc} & \textbf{AUC} & \textbf{DeB} & \textbf{RoB} \\
\midrule
Distance learning            & 4{,}314 & 98.79 & 99.85 & 96.64 & 99.80 & $-$0.65 & $-$2.80 \\
Car-free cities              & 4{,}102 & 99.61 & 99.99 & 99.59 & 99.99 & +0.29 & +0.27 \\
Electoral college            & 3{,}440 & 99.48 & 100.00 & 90.06 & 99.85 & +0.53 & $-$8.89 \\
Seeking multiple opinions    & 3{,}104 & 96.01 & 99.68 & 98.16 & 99.97 & $-$2.19 & $-$0.04 \\
Mandatory extracurriculars   & 2{,}812 & 98.36 & 99.82 & 98.12 & 99.68 & $-$0.64 & $-$0.88 \\
Summer projects              & 1{,}902 & 97.79 & 99.81 & 97.21 & 99.77 & $-$1.37 & $-$1.95 \\
Facial action coding         & 1{,}834 & 99.24 & 99.97 & 99.84 & 99.99 & +0.77 & +1.37 \\
Community service            & 1{,}100 & 98.64 & 99.97 & 99.82 & 100.00 & +0.09 & +1.27 \\
A Cowboy Who Rode the Waves  & 1{,}046 & 96.46 & 99.96 & 98.47 & 99.97 & $-$3.16 & $-$1.15 \\
Grades for extracurriculars  &     980 & 99.18 & 99.94 & 99.08 & 99.99 & $-$0.41 & $-$0.51 \\
Cell phones at school        &     926 & 99.46 & 99.97 & 99.35 & 99.99 & $-$0.11 & $-$0.22 \\
Phones and driving           &     830 & 98.67 & 99.97 & 97.71 & 99.94 & +1.07 & +0.11 \\
Driverless cars              &     728 & 99.59 & 99.99 & 99.45 & 100.00 & +0.69 & +0.55 \\
Exploring Venus              &     628 & 93.47 & 99.98 & 99.84 & 100.00 & $-$5.26 & +1.11 \\
The Face on Mars             &     620 & 96.94 & 99.70 & 99.35 & 99.99 & $-$1.12 & +1.29 \\
\midrule
\textbf{Mean} & & 98.11 & 99.91 & 98.18 & 99.93 & $-$0.76 & $-$0.70 \\
\textbf{Folds above control} & & & & & & 6/15 & 7/15 \\
\midrule
\multicolumn{8}{@{}l}{\emph{controls, mean over folds: word-frequency 98.88, length-only 64.16}} \\
\bottomrule
\end{tabular}
\end{table}

\paragraph{Replication and calibration.} Repeating all 15 folds with
\texttt{roberta-base} leaves the picture unchanged, so the observation is not
specific to one architecture. The two are not matched in scale, so this does
not establish independence from capacity. Their fold-level margins correlate at
$-0.15$, so one detector's weak topic is no warning for another's. What accuracy is lost is not lost in the representation: ROC-AUC
never falls below 99.68\% for either encoder, yet on its worst fold RoBERTa
recovers only 80.17\% of generated assignments at the default cut point. What
fails to travel is the decision threshold. Re-scoring each fold at its
accuracy-maximising cut point recovers the two worst folds to 98.84\% and
97.61\%, but they need opposite corrections, and choosing one per fold requires
the labels being predicted. Even so, each encoder clears the control on only 9
of 15 folds, so calibration accounts for where the accuracy went without
addressing what it shows.

\section{Conclusion and Future Work}

On this corpus a detector's false positives are not shared equally. The rate at
which authentic student work is flagged as generated rises at every step from
0.92\% at grade 1 to 5.18\% at grade 6, so the most highly graded writing
carries roughly five times the risk of the least. Because authentic work
carries one ground-truth label whatever its quality, that gradient is a
difference in error rates rather than a difference in what is being predicted,
and in a setting where the error attaches to a named student it is a fairness
concern.

The detectors producing it are not weak: they average 98.11\% and 98.18\% on a
topic absent from training, the figure a conventional evaluation reports. An
authorship-blind control counting only word frequencies averages 98.88\% on the
same folds, so that figure does not establish authorship detection either.
Accuracy is uninformative twice over: it shows neither what the detector
responds to nor who absorbs its errors. We do not identify the mechanism.
Within grade bands the flagged work is the more formally written, consistent
with the detector responding to formal register, a property that travels with
stronger writing without being it; establishing that would require manipulating
formality and observing the verdict change. The disparity does not depend on
the explanation.

What follows is a set of safeguards rather than a fix, and we did not test
whether they reduce the disparity. An evaluation supporting educational use
could report false-positive rates by student group rather than a single
accuracy, compare against an authorship-blind control, include a topic absent
from training, and give the two error rates separately. Where detector output
reaches an academic-integrity process, these findings favour treating it as one
input for human review rather than a finding in itself
\cite{weberwulff2023,giray2024}.

The conclusions are bounded. The evidence is one cohort and one corpus family
of school-level argumentative writing, scored by two encoder-only detectors at
a single seed, so the pattern is untested on university coursework or on
larger, zero-shot and commercial detectors. Generator coverage is that of
DAIGT, and the formality result rests on unweighted means rather than a
significance-tested effect. Whether the gradient survives a fairness-aware
training objective is the natural next step.

\end{document}